\documentclass[conference]{IEEEtran}
\IEEEoverridecommandlockouts

\usepackage{cite}
\usepackage{amsmath,amssymb,amsfonts,bm,mathtools}
\usepackage{booktabs}
\usepackage{multirow}
\usepackage{graphicx}
\usepackage{xcolor}
\usepackage{cite}
\usepackage{url}
\usepackage{array}
\usepackage{enumitem}
\usepackage{amsmath,amssymb,bm,mathtools}
\usepackage{booktabs,tabularx,array,multirow}
\usepackage{graphicx}
\usepackage{microtype}
\usepackage{xcolor}
\usepackage[hidelinks]{hyperref}

\newcolumntype{Y}{>{\raggedright\arraybackslash}X}
\newcolumntype{P}[1]{>{\raggedright\arraybackslash}p{#1}}
\DeclareMathOperator{\softmax}{softmax}
\DeclareMathOperator{\Pool}{Pool}
\DeclareMathOperator{\LN}{LN}
\DeclareMathOperator{\GELU}{GELU}

\DeclareMathOperator{\NMSE}{NMSE}

\def\BibTeX{{\rm B\kern-.05em{\sc i\kern-.025em b}\kern-.08em
    T\kern-.1667em\lower.7ex\hbox{E}\kern-.125emX}}

\begin{document}

\title{ISACMoE: Modality-Specific Expert Adaptation with CSI-Anchored Selective Fusion for Multimodal Wireless Inference
\thanks{This material is based upon work supported by the National Science Foundation under Grant Numbers CNS-2548912, CNS-2318726, and CNS-2232048. This research used in part resources on the Palmetto Cluster at Clemson University under National Science Foundation awards MRI 1228312, II NEW 1405767, MRI 1725573, and MRI 2018069. The views expressed in this article do not necessarily represent the views of NSF or the United States government.}}
\author{\IEEEauthorblockN{ Md Raihan Uddin, Alireza Mohammadhosseini, Alireza Ebrahimi Dorcheh, Fatemeh Afghah}
\IEEEauthorblockA{\textit{Holcombe Department of Electrical and Computer Engineering, Clemson University, Clemson, SC, USA} \\
\{uddin2, amoham4, alireze, fafghah\}@clemson.edu}
}

\maketitle

\begin{abstract}

Reliable connectivity for connected vehicles and autonomous robots depends on understanding how surrounding geometry and motion affect wireless propagation. Radar and LiDAR provide complementary observations of these conditions, yet incorporating their information into wireless inference remains challenging: independently pretrained communication and sensing encoders produce representations with different physical meanings, spatial structures, and feature statistics. We propose \textit{ISACMoE}, a multimodal architecture that integrates these heterogeneous pretrained models through a compact trainable interface while keeping their backbones frozen. The central contribution is to separate modality-specific adaptation from communication-directed fusion. Dedicated residual experts adapt each modality before interaction, while channel state information (CSI) serves as the reference for selectively retrieving and incorporating sensing evidence. This design preserves modality-specific processing and produces a common communication representation for channel estimation, direction-sector prediction, and angular inference. We evaluate ISACMoE on Multimodal-Wireless, which couples synchronized sensing observations with ray-traced wireless channels in simulated vehicular environments. Using CSI, temporal Radar observations, and LiDAR point clouds, the proposed interface improves in-distribution channel and direction-sector inference over shared adaptation, with the clearest benefits in LiDAR-containing configurations. Frozen-representation probes further demonstrate its utility for angular estimation. Our experimental results establish a practical foundation for reusing pretrained sensing and wireless models in communication-aware perception, opening a path toward environment-assisted beam management and channel inference for connected vehicles, autonomous robots, and industrial wireless networks.
\end{abstract}


\vspace{-2pt}
\section{Introduction}

\vspace{-2pt}
Connected autonomous driving requires vehicles to exchange information for cooperative perception, coordination, and access to roadside computing while navigating environments that continually reshape their wireless links \cite{cui2022cooperative}. The vehicles, buildings, and roadside objects observed by perception sensors also block, reflect, and scatter communication signals \cite{fei2024spatial}. A truck entering the line of sight or a vehicle turning through an intersection can therefore change both the driving scene and the propagation conditions. This physical coupling creates an opportunity to use environmental perception for wireless inference: Radar provides motion- and reflection-related observations, while LiDAR captures geometry that can help identify potential obstacles and propagation paths. Combining these observations with channel state information (CSI) can provide a richer basis for estimating channels and inferring communication directions than radio observations alone. Making this evidence useful to the wireless system creates an opportunity to connect environmental perception with the channel and directional information needed for reliable connectivity.

This convergence is reflected in both standardization and industrial roadmaps. ITU-R Recommendation M.2160 identifies integrated sensing and communication (ISAC) as an IMT-2030 usage scenario, and 3GPP TS 22.137 specifies ISAC service requirements in Release 19 \cite{varshney2026isac}. ETSI’s ISAC use-case report considers autonomous navigation and industrial robotics, while the 5G Alliance for Connected Industries and Automation (5G-ACIA) identifies applications involving mobile assets, flexible production flows, and the integration of radio sensing with other sensors \cite{elnashar2026integrated}. These developments motivate learning architectures that connect communication measurements with heterogeneous environmental observations. Within this broader direction, our focus is sensing-assisted wireless inference: using Radar and LiDAR to enrich channel representations for communication-related tasks. Synchronized sensing-communication datasets enable direct study of these relationships rather than treating the physical environment as an unobserved nuisance~\cite{bachmann2022multimae}. In parallel, wireless foundation models such as LWM and WiFo provide reusable representations learned from large collections of wireless channels~\cite{alikhani2024large,liu2025wifo, uddin2026rfprompt}. These developments motivate architectures that reuse strong pretrained encoders while learning compact interfaces for sensing-assisted wireless inference.
The central difficulty is not merely accommodating different input dimensions. CSI, Radar, and LiDAR differ in physical meaning, sampling structure, token count, and feature statistics. A common feature width makes the representations computationally compatible, but it does not determine how each modality should be transformed or whether its information is useful for a particular sample. Moreover, sensing utility is task- and domain-dependent: a modality that improves channel estimation may offer little benefit for beam classification, and an in-distribution gain may not survive a held-out environment. Multimodal processing should therefore preserve CSI, specialize heterogeneous features before interaction, and selectively admit sensing information.

\vspace{-2pt}
\subsection{Motivations and Key Contributions}
Two questions arise in this setting. First, how should representations from independently pretrained encoders be adapted without forcing all modalities through one shared nonlinear transformation$?$, Second, which sensing evidence should modify CSI for a given sample$?$, We address these questions through two distinct modules.
The first module is a \emph{modality-specific expert interface}. Each encoder output is linearly projected to a common width and then transformed by a residual feed-forward expert dedicated to physical modality. The projection addresses the dimensional mismatch, whereas the expert learns modality-dependent adaptation within the common latent space. This construction is inspired by modality-conditioned feed-forward processing in multiway Transformer architectures such as VLMo~\cite{bao2022vlmo}, but it is adapted to pretrained wireless and sensing encoders rather than image-text tokens.
The second module is \emph{CSI-anchored selective fusion}. CSI is retained as the reference because it directly represents the communication observation. CSI tokens query Radar and LiDAR features independently, and a sample-level sigmoid gate controls each sensing residual. This asymmetric design does not assume that every available sensor is useful. When sensing evidence is weak, the direct CSI path remains intact.

The main contributions are summarized as follows.
\begin{itemize}[leftmargin=*]
    \item \textbf{Modality-specific expert adaptation:} A linear projection and a residual feed-forward expert, one per physical modality, adapt each pretrained CSI, Radar, or LiDAR token bank before cross-modal mixing.
    \item \textbf{CSI-anchored selective fusion:} CSI-query cross-attention retrieves Radar and LiDAR evidence despite heterogeneous token counts. Independent sigmoid gates and residual scales regulate each sensing path while preserving the CSI token sequence.
    \item \textbf{A reusable representation across diverse wireless inference objectives:} We evaluate a common representation across high-dimensional channel reconstruction, discrete direction-sector classification, and continuous estimation of angle of arrival (AoA), departure (AoD), and zenith (ZoA). These tasks require different output structures and predictive information, spanning the complex-valued channel response and propagation geometry. Channel reconstruction and sector classification jointly train the representation; angular heads subsequently assess the information retained in that representation with all encoder, adaptation, and fusion parameters frozen.

    \item \textbf{Controlled evaluation in multimodal vehicular environments:} Using synchronized CSI, temporal Radar observations, and LiDAR point clouds from Multimodal-Wireless, we distinguish the benefit of sensing from the benefit of modality-specific adaptation through sensor ablations and projection-only and shared-FFN controls. The results identify consistent in-distribution advantages in LiDAR-containing configurations, while held-out-environment evaluation characterizes the limits of sensing transfer.


\end{itemize}

\begin{figure}[t!]
\centering
\includegraphics[width=\columnwidth]{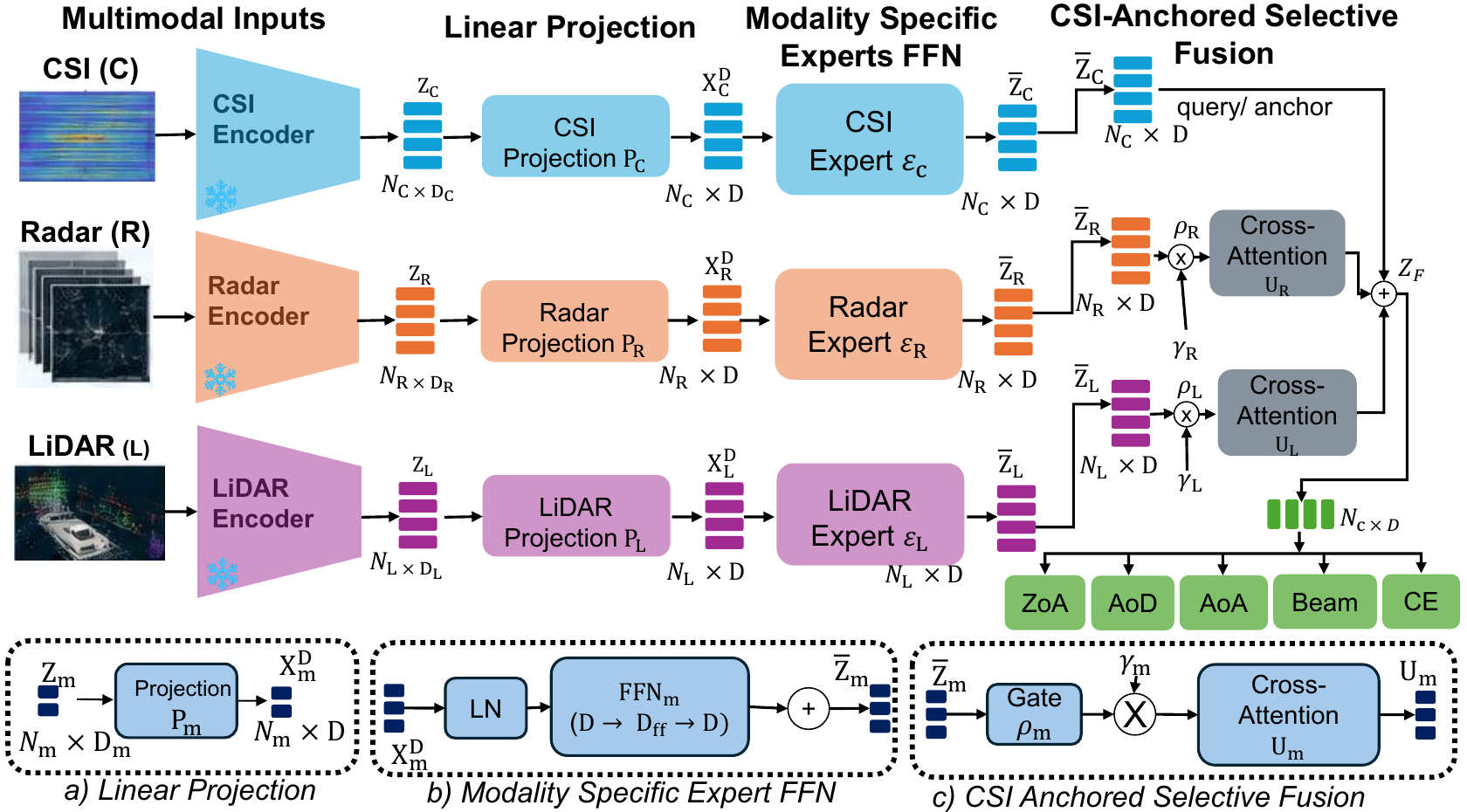}
\caption{Overview of the locked ISACMoE architecture. Modality specialization is applied before fusion, while CSI-anchored cross-attention remains the only cross-modal interaction mechanism.}
\label{fig:architecture}
\end{figure}


\section{Related Work}
\label{sec:related_work}
\vspace{-2pt}
\noindent\textbf{Pretrained Wireless and Sensing Representations.}
LWM learns reusable channel representations with a self-supervised Transformer, while WiFo uses masked modeling to support heterogeneous space-time-frequency channel prediction ~\cite{alikhani2024large,liu2025wifo, uddin2026rfprompt}. SpectrumFM instead operates on in-phase and quadrature (IQ) measurements and targets spectrum-management tasks~\cite{zhou2025spectrumfm}. These models motivate encoder reuse, but independently pretrained representations are not automatically compatible with a new multimodal task.

\noindent\textbf{Multimodal Sensing-Assisted Communications.}
WiFo-MiSAC combines multimodal token interaction with shared and modality-specific expert processing and CSI-related representation alignment~\cite{liu2026wifo-misac}. JEPA-MSAC learns predictive multimodal latent states from temporal observations and transfers them to downstream wireless tasks~\cite{zheng2026jepa}. 
Our work addresses the integration of independently pretrained wireless and sensing encoders with heterogeneous temporal inputs: Radar provides a short causal history, while CSI and LiDAR capture the current observation. ISACMoE separates modality-specific adaptation from communication-directed fusion, enabling each expert to transform its modality's features before CSI queries selectively retrieve sensing evidence while preserving a direct CSI residual path. This compact trainable interface combines temporal sensing context with current channel and scene observations to support channel reconstruction, direction-sector classification, and continuous angular estimation without retraining the pretrained backbones.


\noindent\textbf{Modality-Specific Expert Processing.}
Sparse MoE models learn token-to-expert routing, while Soft MoE constructs continuous token slots processed by expert networks~\cite{shazeer2017outrageously,fedus2022switch,puigcerver2024sparse}. VLMo follows a different principle: modality-conditioned feed-forward transformations are embedded in a shared Transformer architecture~\cite{bao2022vlmo}. ISACMoE adopts this simpler modality-expert principle at the interface between pretrained encoders and selective fusion. Expert assignment is deterministic by modality rather than learned through top-$k$ routing. 
\vspace{-2pt}
\section{System Model and Multimodal Data Generation}
\label{sec:system}
\vspace{-2pt}
The Multimodal-Wireless environment combines CARLA-based driving scenes and vehicle motion with Sionna-based wireless channel generation for the same physical scenario 
\cite{mao2026multimodal}. This coupling provides synchronized communication and sensing observations for each vehicle infrastructure interaction. CARLA supplies the dynamic road geometry and sensor viewpoints, and Sionna maps the scene and transmitter receiver configuration into path-dependent wireless channel quantities. The resulting samples connect the traffic environment, sensing, and the communication link within a common reference frame.
We consider a vehicle-to-infrastructure link between a moving vehicle and a roadside unit (RSU), a fixed communication node equipped with Radar and LiDAR. These sensors observe motion and surrounding geometry that influence wireless propagation. Our goal is to combine their observations with CSI to support channel reconstruction, direction-sector prediction, and angular estimation. At reference time $t$, the locked model observes
\begin{equation}
\mathcal X_t=\{X_C(t),\,X_R(t-T_R+1:t),\,P_L(t)\},
\label{eq:observations}
\end{equation}
where $C$, $R$, and $L$ denote CSI, RSU Radar, and RSU LiDAR. Radar uses a causal window of $T_R=4$ frames ending at $t$; CSI and LiDAR use one observation at $t$. Temporal windows remain within a sequence and contain no future samples. The evaluated modality cells are $\mathcal S\in\{C,CR,CL,CRL\}$.
For each active modality $m\in{C,R,L}$, the frozen pretrained encoder $E_m^{\mathrm{enc}}$ maps the modality input $X_m$ to a token sequence
$ Z_m=E_m^{\mathrm{enc}}(X_m)\in\mathbb R^{N_m\times D_m},$
where $N_m$ is the number of output tokens and $D_m$ is the native feature width of encoder $m$. 



\subsection{Channel and Direction Targets}

At reference time $t$, let $\mathcal P_t$ denote the set of valid propagation paths between the transmitter and receiver.
The frequency-domain channel is synthesized from valid paths as $H_{a,k}(t)=\sum_{\ell\in\mathcal P_t}c_{a,\ell}(t)\exp(-j2\pi f_k\tau_\ell(t))$, where $c_{a,\ell}$ and $\tau_\ell$ 
follow the stored Sionna convention~\cite{aoudia2025sionna}. 
Here, $a$ indexes the antenna channel, $k$ indexes the subcarrier, and $\mathcal{P_t}$ denotes the set of valid propagation paths at time $t$. For path $\ell$, $c_{a,\ell}(t)$ is its complex coefficient for antenna channel $a$, $\tau_\ell(t)$ is its propagation delay, and $f_k$ is the frequency associated with subcarrier (k). The strongest valid path is defined by $\ell^\star=\arg\max_{\ell\in\mathcal P_t}w_\ell$, from which AoA, AoD, and ZoA are obtained as the receiver azimuth $\phi_r$, transmitter azimuth $\phi_t$, and receiver zenith $\theta_r$, respectively. Path metadata is used only for supervision and is never provided to the model. The beam target is a direction-derived sector index, $b_{\mathrm{dir}}=\left\lfloor \frac{\operatorname{mod}(\phi_r+\pi,2\pi)}{2\pi}N_b \right\rfloor$, with $N_b=32$. It is therefore not the power-optimal beam of an explicitly evaluated codebook; beam prediction and AoA should instead be interpreted as related discrete and continuous targets derived from the same underlying direction.



\section{Proposed ISACMoE Architecture}
\label{sec:isacmoe}
\vspace{-3pt}

This section details how ISACMoE adapts pretrained modality features and incorporates sensing evidence into the CSI representation. Figure \ref{fig:architecture} summarizes the architecture; the following subsections describe its components. The architecture addresses two challenges: adapting heterogeneous encoder features for wireless inference and selecting the sensing information that should contribute to the CSI representation. Each modality is first mapped to a common feature width and adapted by a dedicated residual feed-forward expert. CSI then queries the Radar and LiDAR features through separate cross-attention branches, with learned gates controlling their contributions. The resulting representation retains a direct CSI residual path and supports task-specific prediction heads.
\vspace{-3pt}
\subsection{Pretrained Encoders}
CSI uses a pretrained LWM encoder on one antenna subcarrier snapshot~\cite{alikhani2024large}. Radar frames are encoded independently by a transferred Swin-T spatial backbone and combined by a trainable causal temporal Transformer~\cite{liu2021swin}. LiDAR uses PointPillars and a Bird's Eye View (BEV) backbone followed by fixed $16\times32$ spatial pooling, giving 512 tokens~\cite{lang2019pointpillars}. If the transferred LiDAR interface expects intensity but only XYZ is available, intensity is filled with zero under the recorded input convention. The pretrained backbone parameters remain frozen in the primary adaptation study.
\vspace{-2pt}
\subsection{Common-Width Linear Projection}
Because encoder widths differ, each modality uses its own projection. A LayerNorm is applied on the native width, followed by a learned linear map:
$X_m^D=\LN(Z_m)W_m^{\mathrm{proj}}+\mathbf 1(b_m^{\mathrm{proj}})^{\mathsf T}
\in\mathbb R^{N_m\times D},$
where $D=128$. This operation changes only the feature width; token count, order, and modality identity are preserved.
\vspace{-2pt}
\subsection{Modality-Specific Expert FFNs}
For $m\in\{C,R,L\}$, the projected tokens are transformed by a dedicated residual FFN: $\mathcal E_m(X) =\GELU\!\left(\LN(X)W_{m,1}+\mathbf 1b_{m,1}^{\mathsf T}\right)W_{m,2} +\mathbf 1b_{m,2}^{\mathsf T},$ $\bar Z_m =X_m^D+\mathcal E_m(X_m^D).$
The default hidden width is $D_{\mathrm{ff}}=4D=512$. 
The hidden width is \(D_{\mathrm{ff}}=4D=512\). Each modality has a separately parameterized expert whose weights are learned jointly with the fusion and prediction modules. Tokens are assigned according to their source modality, allowing each expert to adapt the distinct feature space of its pretrained encoder. This modality-specific adaptation precedes the learned selection of sensing contributions in the fusion stage.

Separating linear projection and residual FFN gives the two modules distinct responsibilities. The projection solves width incompatibility, whereas the expert FFN learns a modality-dependent correction in the common latent space. The residual path preserves the projected representation and prevents the newly initialized expert from replacing it outright.

\subsection{CSI-Anchored Selective Fusion}
CSI remains the reference sequence, while Radar and LiDAR contribute through separate CSI-to-sensing cross-attention branches. Let $H_a$ denote the number of attention heads and $d_h=D/H_a$ the feature width of each head. For sensing modality $m\in{R,L}$ and head $h$, the CSI queries and sensing keys and values are,
$ Q_C^h=\bar Z_CW_Q^h,$
$ K_m^h=\bar Z_mW_{K,m}^h,$
$ V_m^h=\bar Z_mW_{V,m}^h,$
where $W_Q^h\in\mathbb R^{D\times d_h}$ is the CSI query projection and $W_{K,m}^h,W_{V,m}^h\in\mathbb R^{D\times d_h}$ are modality-specific key and value projections. Thus, $Q_C^h\in\mathbb R^{N_C\times d_h}$, whereas $K_m^h,V_m^h\in\mathbb R^{N_m\times d_h}$.

For each CSI query, cross-attention retrieves information from the $N_m$ sensing tokens as
$ U_m^h=\softmax_{\mathrm{keys}}
\left(
\frac{Q_C^h(K_m^h)^{\mathsf T}}{\sqrt{d_h}}+B_m
\right)V_m^h,$
where $B_m\in\mathbb R^{N_C\times N_m}$ is the attention mask: entries associated with valid sensing keys are zero and invalid keys receive $-\infty$ before the softmax. The softmax is normalized over the sensing-token dimension for each CSI query~\cite{vaswani2017attention}, so the sensing sequence length $N_m$ need not equal the CSI sequence length $N_C$. The $H_a$ head outputs are concatenated, projected by $W_{O,m}\in\mathbb R^{D\times D}$, and normalized,
$ U_m=\LN\!\left(\operatorname{Concat}_{h}(U_m^h)W_{O,m}\right) \in\mathbb R^{N_C\times D}.$
A sample-level relevance gate then determines how strongly each sensing branch contributes. Specifically,
$ \rho_m=\sigma\!\left( f_m\!\left[ \Pool(\bar Z_C)\Vert \Pool(U_m) \right] \right),$
where $\Pool(\cdot)$ denotes token-wise average pooling over valid positions, $\Vert$ denotes concatenation, $f_m$ is a learned scalar-valued gating network for modality $m$, and $\sigma(\cdot)$ is the sigmoid function.
Hence, the gate depends on both the CSI representation and the sensing information already retrieved by cross-attention.
Let $a_m\in{0,1}$ indicate whether sensing modality $m$ is physically available and let $d_m^{\mathrm{drop}}\in{0,1}$ denote its training-time modality-retention variable. We use $\widetilde a_m=a_md_m^{\mathrm{drop}}$ during training and $\widetilde a_m=a_m$ during evaluation. The final CSI-indexed representation is
\begin{equation}
Z_F=
\bar Z_C+
\sum_{m\in\{R,L\}}
\widetilde a_m\gamma_m\rho_mU_m
\in\mathbb R^{N_C\times D}.
\label{eq:fused}
\end{equation}
where $\gamma_m$ is a learned scalar that controls the overall residual contribution of sensing modality $m$. Because Radar and LiDAR use independent sigmoid gates, either, both, or neither sensing residual may contribute strongly to a sample. Unavailable or dropped modalities are skipped entirely rather than passed through an all-masked attention operation. The direct residual term $\bar Z_C$ preserves the CSI token index set and ensures that sensing augments, rather than replaces, the communication representation.

\subsection{Task-Specific Heads}
The fused representation supports
$ q\in\{\mathrm{CE},\mathrm{Beam},\mathrm{AoA},\mathrm{AoD},\mathrm{ZoA}\}.$
For task $q$,
$\widehat y_q=h_q(Z_F)$.
The channel-estimation and beam-prediction heads take the average of the fused tokens in \(Z_F\) as input and are trained jointly with the adaptation and fusion modules. 
We retain the model weights from the training epoch with the lowest validation score,
favoring lower channel-estimation error and higher beam-prediction accuracy. We then freeze the representation-producing modules and train separate scalar-output heads for AoA, AoD, and ZoA. This second stage evaluates the angular information retained in \(Z_F\) without modifying the learned representation.


\section{Training Strategy}
\label{sec:training}

The pretrained encoders are frozen. Trainable parameters include the linear projections, modality expert FFNs, Radar temporal module, cross-attention blocks, relevance gates, residual scales, and active task heads. The primary CE-beam representation is trained with
\begin{equation}
\mathcal L=
\lambda_{\mathrm{CE}}\mathcal L_{\mathrm{CE}}
+\lambda_{\mathrm{B}}\mathcal L_{\mathrm{beam}}
+\lambda_{\rho}\mathcal R_{\rho},
\label{eq:training_loss}
\end{equation}
where $\mathcal R_{\rho}$ is the configured sensing-gate regularizer. Radar and LiDAR are independently dropped with probability $0.15$ during training. 
The same availability indicator removes a dropped stream from its expert-to-fusion path.



\section{Downstream Objectives and Metrics}
\label{sec:metrics}
For channel estimation, let $\mathcal P$ denote the comb-pilot coefficients and $\mathcal O_{\mathcal P}$ the observation operator. For sample $n$, the normalized reconstruction error is $e_n=\|\widehat H_n-H_n\|_F^2/(\|H_n\|_F^2+\epsilon)$. We report the linear NMSE, $\NMSE_{\mathrm{lin}}=\frac{1}{N}\sum_{n=1}^{N}e_n$, and its logarithmic form, $\NMSE_{\mathrm{dB}}=10\log_{10}(\NMSE_{\mathrm{lin}})$
For beam-sector prediction, logits $s_n\in\mathbb R^{N_b}$ are converted to probabilities $p_n=\softmax(s_n)$ and optimized with $\mathcal L_{\mathrm{beam}}=-\frac{1}{|\mathcal B|}\sum_{n\in\mathcal B}\log p_n(b_{\mathrm{dir},n})$. We report Top-1, Top-3, Top-5, and mean reciprocal rank, with Top-1 as the primary beam metric.
For AoA and AoD, periodic azimuth error is measured as $e_n^{\phi}=\left|\operatorname{atan2}\!\left(\sin(\widehat\phi_n-\phi_n),\cos(\widehat\phi_n-\phi_n)\right)\right|$. For ZoA, whose target lies in $[0,\pi]$, we use $e_n^{\theta}=|\widehat\theta_n-\theta_n|$. Mean, median, and $90$th-percentile angular errors are reported in radians. ZoA is treated primarily as a diagnostic because its error is close to saturation on this dataset.

Finally, sensing complementarity is measured relative to the same model's CSI-only result. For a CSI-containing modality cell $\mathcal S$, we define $G^{\mathrm{CE}}(\mathcal S)=E(C)-E(\mathcal S)$ and $G^{\mathrm{beam}}(\mathcal S)=A(\mathcal S)-A(C)$, where $E$ denotes linear NMSE and $A$ denotes beam Top-1 accuracy. Positive gains indicate that adding sensing improves performance relative to CSI alone, and absolute scores are reported together with these gains.

\section{Experimental Results}
\label{sec:results}

\subsection{Data Distribution and Experimental Protocol}
Experiments use Multimodal-Wireless under the \texttt{mmw\_p1\_v1} index with RSU-primary sensing~\cite{mao2026multimodal}. Each sample is centered at a common reference time: CSI and LiDAR are reference-time observations, while Radar uses a four-frame causal history. Training contains 6,080 samples from 29 sequences across the urban Town03, Town05, and Town10 environments. Validation and \texttt{id\_dev} contain disjoint Town10 sequences (\texttt{Town10\_curvyroad} and \texttt{Town10\_skybridge}, respectively), so they measure sequence-level generalization within the training domain. In contrast, \texttt{ood\_dev} contains 880 samples from four sunny/rainy Town07 sequences. Because Town07 is an unseen rural environment, this split tests town-level urban-to-rural transfer.
The latent width is $D=128$ and expert hidden width is $D_{\mathrm{ff}}=512$; all pretrained encoders remain frozen. Radar and LiDAR use modality-dropout probability $0.15$. Results are averaged over seeds $\{11,23,47\}$ with a maximum 100-epoch budget and early stopping. Checkpoint selection minimizes $\mathrm{val\_score}=\NMSE_{\mathrm{lin}}-\mathrm{Top1}$. The principal control replaces the three modality-specific FFNs with one shared FFN while retaining the same encoders, projections, fusion, heads, and training protocol. Positive $\Delta_{\mathrm{CE}}=\NMSE_{\mathrm{shared}}-\NMSE_{\mathrm{experts}}$ and $\Delta_{\mathrm{beam}}=\mathrm{Top1}_{\mathrm{experts}} -\mathrm{Top1}_{\mathrm{shared}}$ therefore favor modality-specific adaptation.

\subsection{In-Distribution Channel Estimation and Beam Prediction}

\begin{figure}[t!]
\centering
\includegraphics[width=\columnwidth]{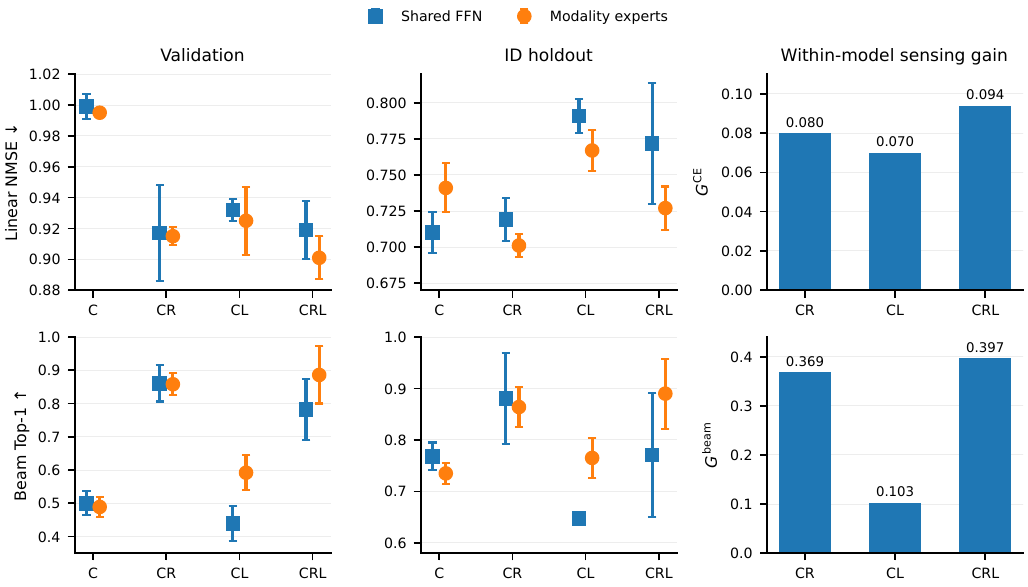}
\caption{In-distribution CE and beam performance. Left and center compare
modality-specific experts with the shared-FFN control on validation and
\texttt{id\_dev}; right shows sensing gains relative to CSI-only performance.
Error bars denote one standard deviation over three seeds.}
\label{fig:main_compact}
\end{figure}

Figure~\ref{fig:main_compact} tests both whether sensing benefits CSI and whether modality-specific adaptation improves over a shared nonlinear
interface.
The two interfaces are similar for $C$ and $CR$, but separate experts are consistently stronger when LiDAR is present. This pattern appears on both validation and the disjoint Town10 holdout, indicating that the benefit is not specific to one trajectory. Within the proposed model, sensing also improves in-distribution CE and beam prediction. Most notably, LiDAR produces negative beam transfer under the shared FFN but positive transfer with modality-specific experts, supporting the separation of modality adaptation from cross-modal fusion.

\subsection{Out-of-Distribution Generalization}
In Table~\ref{tab:ood}, we test whether sensing learned from urban training environments remains useful under an unseen rural domain with different scene geometry and propagation conditions.
\begin{table}[t!]
\centering
\caption{OOD performance on Town07 (mean$\pm$std over seeds 11/23/47).
Lower NMSE and higher beam Top-1 are better.}
\label{tab:ood}
\footnotesize
\setlength{\tabcolsep}{5pt}
\begin{tabular}{lcc}
\toprule
\textbf{Input} & \textbf{NMSE} & \textbf{Beam Top-1}\\
\midrule
$C$   & $0.989\pm.011$ & $0.230\pm.031$\\
$CR$  & $1.011\pm.063$ & $0.448\pm.074$\\
$CL$  & $0.970\pm.046$ & $0.394\pm.051$\\
$CRL$ & $0.962\pm.010$ & $0.460\pm.017$\\
\bottomrule
\end{tabular}
\end{table}
The OOD effect is task dependent. LiDAR improves both CE and beam prediction, whereas Radar improves beam prediction but slightly degrades channel reconstruction. The combined $CRL$ configuration performs best on both metrics, showing that the sensing streams retain complementary information under the Town07 shift. The Radar-only CE result also shows that sensing utility depends on the downstream objective rather than modality availability alone.

\subsection{Frozen Angular Probes}
In Table~\ref{tab:angular_compare}, Frozen angular probes test whether the learned representation retains propagation geometry beyond the jointly trained CE and beam objectives. Only the AoA, AoD, and ZoA heads are trained.
\begin{table}[t]
\centering
\caption{Validation angular MAE in radians from frozen probes (mean$\pm$std over seeds 11/23/47). Lower is better.}
\label{tab:angular_compare}
\scriptsize
\setlength{\tabcolsep}{3pt}
\renewcommand{\arraystretch}{0.94}
\begin{tabular}{lcccc}
\toprule
& \multicolumn{2}{c}{\textbf{AoA}}
& \multicolumn{2}{c}{\textbf{AoD}}\\
\cmidrule(lr){2-3}\cmidrule(lr){4-5}
\textbf{Input}
& \textbf{Exp.} & \textbf{Shr.}
& \textbf{Exp.} & \textbf{Shr.}\\
\midrule
$C$   & $1.469\pm0.057$ & $1.396\pm0.067$
      & $0.560\pm0.031$  & $0.567\pm0.070$\\
$CR$  & $0.398\pm0.068$  & $0.342\pm0.058$
      & $0.234\pm0.036$  & $0.264\pm0.058$\\
$CL$  & $0.791\pm0.157$  & $0.692\pm0.059$
      & $0.379\pm0.024$  & $0.437\pm0.073$\\
$CRL$ & $0.349\pm0.008$  & $0.290\pm0.042$
      & $0.207\pm0.033$  & $0.183\pm0.014$\\
\midrule
& \multicolumn{4}{c}{\textbf{ZoA}}\\
\cmidrule(lr){2-5}
\textbf{Input}
& \multicolumn{2}{c}{\textbf{Exp.}}
& \multicolumn{2}{c}{\textbf{Shr.}}\\
\midrule
$C$   & \multicolumn{2}{c}{$0.018\pm0.002$}
      & \multicolumn{2}{c}{$0.018\pm0.002$}\\
$CR$  & \multicolumn{2}{c}{$0.015\pm0.002$}
      & \multicolumn{2}{c}{$0.016\pm0.001$}\\
$CL$  & \multicolumn{2}{c}{$0.011\pm0.001$}
      & \multicolumn{2}{c}{$0.014\pm0.002$}\\
$CRL$ & \multicolumn{2}{c}{$0.013\pm0.002$}
      & \multicolumn{2}{c}{$0.013\pm0.002$}\\
\bottomrule
\end{tabular}
\end{table}
Sensing substantially improves AoA and AoD relative to CSI alone, confirming that the frozen representation retains useful directional structure. The expert-vs-shared comparison is nevertheless task dependent: the shared FFN is stronger on AoA, while modality-specific experts are competitive or better on several AoD cells. ZoA is nearly saturated and therefore provides little separation between the two interfaces.
 
\subsection{Mechanism Diagnostics}
\begin{figure}[t]
\centering
\includegraphics[width=0.48\columnwidth]{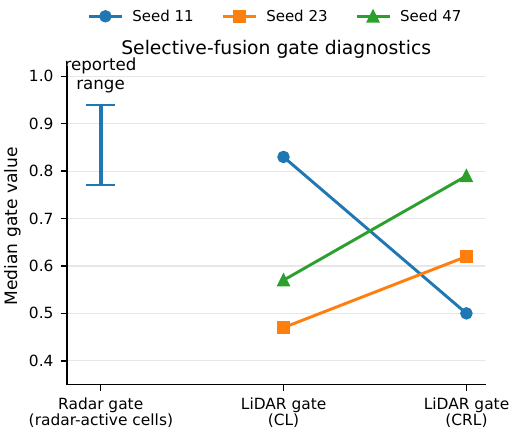}\hfill
\includegraphics[width=0.48\columnwidth]{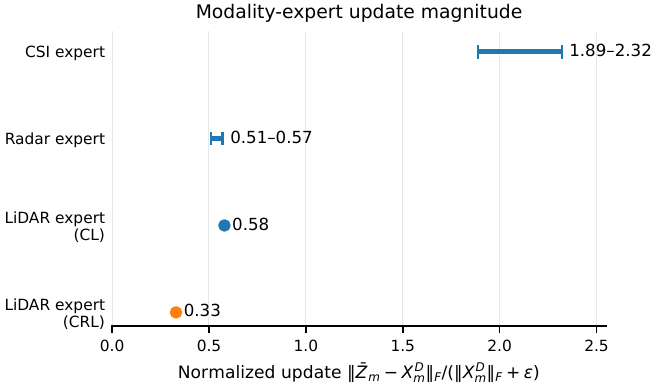}
\caption{Mechanism diagnostics: (a) validation sensing gates and
(b) normalized expert-update magnitudes.}
\label{fig:mechanism}
\vspace{-2mm}
\end{figure}

Figure~\ref{fig:mechanism} examines whether the sensing branches and modality-specific experts are actively used.
Radar gates remain consistently active, while LiDAR gating varies more across seeds and modality combinations, indicating configuration-dependent sensing use rather than branch collapse. The normalized expert correction, $r_m=\|\bar Z_m-X_m^D\|_F/(\|X_m^D\|_F+\epsilon)$, is largest for CSI and smaller for Radar and LiDAR. Thus, the learned experts perform distinct modality-dependent corrections rather than identical transformations. These diagnostics describe model behavior and are not interpreted as causal importance measures.

\subsection{Ablations and Computational Cost}
 
Table~\ref{tab:ablation_compact} tests three design choices: whether projection alone is sufficient, whether adding the visual/map stream is beneficial, and whether modality-specific experts introduce substantial overhead. Panels (a)--(b) are seed-11 development screens.
\begin{table}[t]
\centering
\caption{Ablations and preliminary complexity. Negative map deltas denote
performance degradation.}
\label{tab:ablation_compact}
\scriptsize
\setlength{\tabcolsep}{2.6pt}
\renewcommand{\arraystretch}{0.92}
\begin{tabular}{lccc@{\hspace{10pt}}lrrrr}
\toprule
\multicolumn{4}{c}{\textbf{(a) Interface: Beam Top-1}}
&
\multicolumn{5}{c}{\textbf{(b) Visual/map transfer}}\\
\cmidrule(lr){1-4}\cmidrule(lr){5-9}
\textbf{Input}
& \textbf{Proj.}
& \textbf{Shared}
& \textbf{Experts}
&
\textbf{Input}
& \textbf{NMSE}
& $\Delta$\textbf{CE}
& \textbf{Beam}
& $\Delta$\textbf{Beam}\\
\midrule
$C$   & 0.17 & 0.50 & 0.47
& $CM$   & 1.035 & -0.039 & 0.15 & -0.32\\
$CR$  & 0.84 & 0.81 & 0.85
& $CRM$  & 0.948  & -0.026 & 0.77 & -0.08\\
$CL$  & 0.28 & 0.42 & 0.65
& $CLM$  & 1.007 & -0.096 & 0.26 & -0.39\\
$CRL$ & 0.88 & 0.88 & 0.90
& $CRLM$ & 0.927  & -0.015 & 0.78 & -0.11\\
\midrule
\multicolumn{9}{c}{\textbf{(c) Preliminary complexity}}\\
\cmidrule(lr){1-9}
\textbf{Model}
& \multicolumn{2}{c}{\textbf{Parameters}}
& \textbf{Trainable}
& \multicolumn{2}{c}{\textbf{CSI ms}}
& \multicolumn{3}{c}{\textbf{LiDAR ms}}\\
\midrule
Experts
& \multicolumn{2}{c}{125.32M}
& 1.39M
& \multicolumn{2}{c}{7.9}
& \multicolumn{3}{c}{304--322}\\
Shared FFN
& \multicolumn{2}{c}{124.93M}
& 1.00M
& \multicolumn{2}{c}{7.4}
& \multicolumn{3}{c}{305--322}\\
\bottomrule
\end{tabular}
\end{table}
Projection alone is insufficient, particularly for LiDAR-containing inputs; the shared FFN improves the interface, and modality-specific adaptation provides a further gain. Conversely, adding the visual/map stream degrades both CE and beam across all tested cells, showing that additional modalities are not automatically beneficial and motivating the locked $C/R/L$ configuration. Finally, separate experts add only about $0.39$M trainable parameters, while measured latency remains dominated by the sensing encoders. The complexity figures are preliminary because the profiled implementation still instantiates an unused map expert.

\section{Conclusion}
\label{sec:conclusion}
We presented ISACMoE, a communication-centered multimodal architecture that separates dimensional alignment, modality-specific adaptation, and CSI-anchored cross-modal fusion. The key novelty is to retain independently pretrained CSI, Radar, and LiDAR representations while adapting each modality with its own residual expert before selective sensing transfer into the CSI stream. Across in-distribution and out-of-distribution evaluations, the proposed design shows that sensing can provide complementary information for channel estimation, beam prediction, and directional inference, with the strongest benefits arising when heterogeneous sensing modalities are combined. The results also show that not every modality is beneficial  projection alone is insufficient, and an additional visual/map stream introduces negative transfer. Overall, ISACMoE demonstrates that lightweight modality-specific adaptation can improve multimodal communication inference without requiring a shared encoder or complex learned routing, while adding only modest trainable overhead.

\bibliographystyle{IEEEtran}
\bibliography{reference}

\end{document}